\documentclass[letterpaper, 10 pt, conference]{ieeeconf}

\IEEEoverridecommandlockouts
\usepackage{amsmath}
\usepackage{amssymb,mathtools,bm}
\usepackage{booktabs}
\usepackage{array}
\usepackage{graphicx}
\usepackage[percent]{overpic}
\usepackage{xcolor}
\usepackage{tikz}
\usetikzlibrary{arrows.meta,positioning,shapes.geometric,fit,calc,shadows}
\usepackage[hidelinks,hypertexnames=false]{hyperref}
\hypersetup{
  pdftitle={ECoRetarget: Edge-based Coordinated Retargeting via Receding Horizon Optimization},
  pdfauthor={Xiaozihua Li, Haoze Li, Mingming Zhang, Jun Zhang}
}

\usepackage{algorithm}
\usepackage{float}
\usepackage[indLines,noEnd]{algpseudocodex}
\usepackage{makecell}

\floatname{algorithm}{Algo}

\definecolor{stateblue}{RGB}{225,238,248}
\definecolor{stateorange}{RGB}{253,235,208}
\definecolor{stategreen}{RGB}{226,239,218}
\definecolor{statered}{RGB}{249,220,220}
\definecolor{stategray}{RGB}{238,238,238}

\tikzset{
  state/.style={
    draw,
    rounded corners,
    minimum width=2.45cm,
    minimum height=0.9cm,
    align=center,
    font=\small,
    thick
  },
  stateblue/.style={state,fill=stateblue},
  stateorange/.style={state,fill=stateorange},
  stategreen/.style={state,fill=stategreen},
  statered/.style={state,fill=statered},
  stategray/.style={state,fill=stategray},
  trans/.style={-{Latex[length=2.3mm]},thick},
  dtrans/.style={-{Latex[length=2.3mm]},thick,dashed},
  block/.style={
    draw,
    rounded corners,
    minimum width=3.0cm,
    minimum height=0.85cm,
    align=center,
    font=\small
  }
}

\newtheorem{proposition}{Proposition}

\def\sl{\mathfrak{sl}}

\def\Eq{Eq.~\eqref}

\newlength{\robotTitleImageGap}
\newlength{\robotImageTimeGap}
\newlength{\robotBetweenRowsGap}
\newlength{\robotTimeCaptionGap}
\newcommand{\robotpanelheads}[3]{%
  \hbox to \linewidth{%
    \hbox to .324\linewidth{{\fontsize{7.5pt}{8.5pt}\selectfont #1}\hfil}%
    \hfil
    \hbox to .324\linewidth{{\fontsize{7.5pt}{8.5pt}\selectfont #2}\hfil}%
    \hfil
    \hbox to .324\linewidth{{\fontsize{7.5pt}{8.5pt}\selectfont #3}\hfil}%
  }%
}
\newcommand{\robotpaneltimes}[3]{%
  \hbox to \linewidth{%
    \hbox to .324\linewidth{{\color{black!70}\fontsize{7pt}{8pt}\selectfont #1}\hfil}%
    \hfil
    \hbox to .324\linewidth{{\color{black!70}\fontsize{7pt}{8pt}\selectfont #2}\hfil}%
    \hfil
    \hbox to .324\linewidth{{\color{black!70}\fontsize{7pt}{8pt}\selectfont #3}\hfil}%
  }%
}
\newcommand{\robotfigrow}[7]{%
  \par\noindent
  \vbox{%
    \offinterlineskip
    \robotpanelheads{#1}{#2}{#3}%
    \kern\robotTitleImageGap
    \hbox{\includegraphics[width=\linewidth]{#4}}%
    \kern\robotImageTimeGap
    \robotpaneltimes{#5}{#6}{#7}%
  }%
  \par\nobreak
}

\makeatletter
\def\endfigure{\end@float}
\def\endtable{\end@float}
\makeatother
\usepackage[caption=false,font=footnotesize]{subfig}

\title{\LARGE \bf
ECoRetarget: Edge-based Coordinated Retargeting \\ via Receding Horizon Optimization
}

\author{Xiaozihua Li$^1$, Haoze Li$^1$, Mingming Zhang$^{2,\dagger}$, and Jun Zhang$^{1,\dagger}$
\thanks{$^1$Global College, Shanghai Jiao Tong University, Shanghai, China}
\thanks{$^2$Student Innovation Center, Shanghai Jiao Tong University, Shanghai, China}
\thanks{$^\dagger$Joint corresponding authors: 
\{brucechang,zhangjun12\}@sjtu.edu.cn}
}
\begin{document}

\maketitle
\thispagestyle{empty}
\pagestyle{empty}


\begin{abstract}
Humanoid retargeting must preserve object and environment interactions while satisfying geometric constraints and coordinating motion. Laplacian averaging may obscure individual edge errors, while frame-wise methods limit temporal coordination. 
We therefore present Edge-based Coordinated Retargeting (ECoRetarget), which directly penalizes relative displacement errors along interaction edges and jointly optimizes robot configurations over overlapping receding horizons. Elastic feasibility restoration handles infeasible initializations; multiplier-guided adaptive horizon expansion revisits earlier frames as needed.
On subsets successfully processed by OmniRetarget, ECoRetarget reduces interaction mesh loss by 32.4\% on LaFAN1 and 14.3\% on OMOMO. Across 4,421 OMOMO sequences, edge-based matching reduces mean wrist position and orientation errors by 8.7\% and 17.7\% versus Laplacian matching under matched fixed-window settings. With feasible initialization, all 77 LaFAN1 sequences and 92.24\% of OMOMO sequences satisfy evaluated constraints throughout.
Unitree G1 experiments demonstrate reference motions for reinforcement-learning-based elevated-box jumping and basketball manipulation.
\end{abstract}

\section{Introduction}
\label{sec:introduction}

Human motion demonstrations provide a rich source
of reference motions for humanoid locomotion~\cite{he2024h2o,araujo2026gmr},
terrain traversal, and object manipulation~\cite{omniretarget}.
Transferring these motions to humanoid robots is challenging
because of differences in body morphology and joint structure,
as well as kinematic, collision, and contact constraints~\cite{penco2018robust,darvish2019geometric}.
Existing approaches address these challenges through
whole-body inverse kinematics, skeleton scaling, learning-based
cross-embodiment mappings, and physics-aware optimization~\cite{araujo2026gmr,yan2023imitationnet,xu2026share,
wang2026spark,zhang2026kdmr}.
Beyond matching body poses, successful retargeting must also
preserve spatial relationships among the robot, objects, and
environment. Prior work has explored interaction meshes~\cite{ho2010spatial}, dense geometric matching~\cite{ye2024meshret},
contact regions~\cite{lakshmipathy2025contactrich},
interaction graphs~\cite{wu2026toporetarget}, and
object-frame contact targets~\cite{shin2026hoiretarget}.
OmniRetarget~\cite{omniretarget} employs a Laplacian-based
interaction mesh, while OTRetarget~\cite{besset2026otretarget}
uses optimal transport of surface proximity relations to
jointly retarget robot and object poses at each frame.
We consider prescribed object and environment trajectories
and focus on directly preserving individual interaction
edges. In particular, Laplacian averaging can conceal
individual edge errors and introduce implicit coupling
between robot keypoints.

Temporal coordination presents another challenge.
Sequential frame-wise optimization determines each robot
configuration while keeping previously optimized configurations
fixed. Although temporal regularization encourages smoothness,
it cannot jointly adjust configurations across multiple frames.
This can compromise motions requiring anticipation, such as
bending the knees before a jump or adjusting posture during
landing and recovery. Spacetime optimization and motion
filtering have addressed temporal consistency in animation~\cite{popovic1999physically,tak2005filter}, while recent
robotic approaches explore contact-aware windowed optimization,
progressively extended horizons, and warm-started Receding horizon
optimization~\cite{shin2026hoiretarget,dhedin2026dynaretarget,
liu2026grasp}. Other methods jointly optimize motion timing
and control or allocate additional optimization effort to
selected keyframes~\cite{kim2026dtmr,shi2026str}.
Nevertheless, jointly optimizing an entire demonstration
remains computationally demanding. Receding horizon optimization
offers a more manageable alternative but introduces two
practical challenges: newly introduced frames may have
infeasible initializations, and fixed window lengths may
provide insufficient temporal coordination in some motion
segments while incurring unnecessary computation in others.

We propose \emph{Edge-based Coordinated Retargeting}
(ECoRetarget), which combines edge-based interaction matching
with constrained joint optimization over overlapping
receding horizons. The method incorporates an elastic
feasibility restoration technique for newly introduced frames
and an adaptive horizon expansion strategy that identifies
when additional temporal coordination is beneficial.

Our main contributions are as follows:

\begin{enumerate}
\item \textbf{Analysis and reformulation of interaction objectives.}
We characterize configuration independent environment
residuals, edge error cancellation, and implicit coupling
in the Laplacian formulation. Based on this analysis,
we propose an edge-based objective that directly penalizes
individual robot--robot and robot--environment relative
displacement errors, with independently adjustable weights
for each undirected edge.

\item \textbf{Receding horizon joint optimization.}
We formulate retargeting as constrained joint optimization
over overlapping temporal windows, allowing previously
optimized configurations to be revisited and refined.
This enables preparatory and corrective motions while
enforcing kinematic, collision, and contact constraints.

\item \textbf{Feasible initialization.}
We introduce elastic feasibility restoration using
temporary slack variables to progressively recover
feasible configurations from potentially infeasible
initializations, enabling subsequent constrained
window optimization.

\item \textbf{Adaptive horizon expansion.}
We develop a multiplier-guided strategy that uses
temporal boundary constraint multipliers, together with
complementary velocity-based screening, to selectively
expand optimization windows when additional temporal
coordination is needed.
\end{enumerate}




We evaluate ECoRetarget using a Unitree G1 humanoid
model in MuJoCo~\cite{todorov2012mujoco}, with human motion demonstrations
from LaFAN1~\cite{harvey2020robust} and
OMOMO~\cite{li2023omomo}.
We assess interaction preservation, temporal coordination,
geometric feasibility, and computational cost, and further
demonstrate the resulting motion references in reinforcement
learning and real robot experiments on the Unitree G1. 

\begin{figure}[t]
  \centering
  \includegraphics[width=1\linewidth]{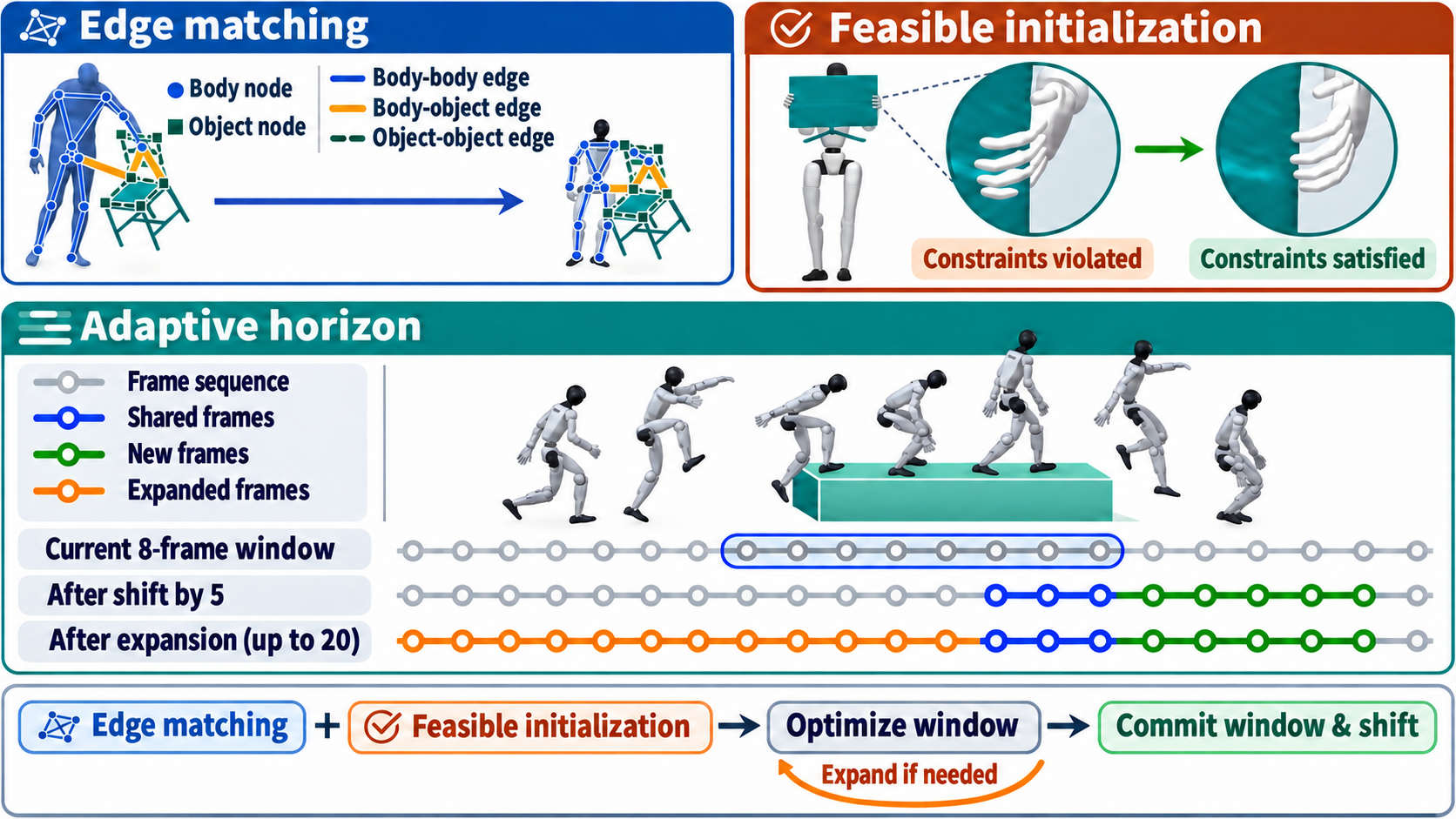}
  \caption{
  Overview of ECoRetarget. (a) Edge-based interaction matching preserves body–body and body-object relationships. (b) Elastic feasibility restoration initializes constrained optimization for newly introduced frames when constraint violations occur. (c) Overlapping windows jointly revise robot configurations and expand leftward when additional temporal coordination is required.
These components are combined within a Receding horizon
optimization pipeline that optimizes, commits, and shifts
the window across the motion sequence.
}
  \label{fig:overview}
\end{figure}

The proposed method is illustrated in Fig.~\ref{fig:overview}.

\section{Edge-Based Coordinated Retargeting}
\label{sec:method}

Given a human demonstration sequence $\{P_t^H\}_{t=0}^{T}$,
we seek a robot trajectory $Q=\{q_t\}_{t=0}^{T}$ that
preserves human motion and spatial interactions while satisfying
kinematic, collision, and contact constraints. Each
$q_t\in\mathcal Q=SE(3)\times\mathcal Q_{\mathrm{joint}}$
contains a floating-base pose and joint angles.

\subsection{Edge-Based Interaction Matching}
\label{subsec:interaction}

Following OmniRetarget~\cite{omniretarget}, we construct
an interaction graph $\mathcal G_t=(\mathcal V_t,\mathcal E_t)$
by Delaunay tetrahedralization of human body keypoints
and sampled object or environment points. The vertices
comprise body keypoints with robot correspondences
$\mathcal R_t$ and prescribed environment points
$\mathcal O_t$. For each edge $\{i,j\}\in \mathcal E_t$,
the relative displacement residual is
\begin{equation}
 g_{t,ij}(q_t)=
 (p_{t,i}^R-p_{t,j}^R)-(p_{t,i}^H-p_{t,j}^H),
 \label{eq:edge_residual}
\end{equation}
where $H$ and $R$ denote reference and target positions. 
Target robot keypoint positions depend on $q_t$ through forward
kinematics, while the reference and environment positions
are prescribed. 
We minimize the edge-based interaction objective
\begin{equation}
 E_t^{\mathrm{edge}}(q_t)=
 \sum_{\{i,j\}\in\mathcal E_t^{RR}\cup\mathcal E_t^{RO}}
 \omega_{t,ij}\|g_{t,ij}(q_t)\|^2,
 \label{eq:edge_objective}
\end{equation}
where $\mathcal E_t^{RR}$ and $\mathcal E_t^{RO}$ denote
robot--robot and robot--object/environment edges,
preserving relative body-keypoint geometry and object/environment interactions, respectively.
Edges connecting environment vertices are omitted because their
residuals are independent of $q_t$. Each edge
is evaluated once with a weight $\omega_{t,ij}\geq0$ that can emphasize task-relevant relationships such as hand-object interactions.

In particular, we assign edge weights using normalized inverse distances
in the reference interaction graph. For each directed
adjacency $i\to j$, define
\begin{equation}
 w_{t,i\to j}=\frac{d_{t,ij}^{-1}}
 {\sum_{k\in\mathcal N_t(i)}d_{t,ik}^{-1}},
 \ d_{t,ij}=\max\left(
\|p^H_{t,i}-p^H_{t,j}\|_2,\varepsilon_d
\right).
 \label{eq:directed_edge_weight}
\end{equation}
Since $\|g_{t,ij}\|=\|g_{t,ji}\|$, the effective
undirected weight is
$\omega_{t,ij}=w_{t,i\to j}+w_{t,j\to i}$.
This preserves both directional contributions while counting each undirected edge only once.

In contrast, the Laplacian objective of
OmniRetarget~\cite{omniretarget} squares weighted
averages of incident edge errors. Such averaging
can conceal individual errors and introduce
implicit coupling between robot keypoints sharing
environment neighbors. Moreover, Laplacian
residuals at environment vertices without robot
neighbors are configuration independent and can
be omitted. The proposed
objective~\eqref{eq:edge_objective} instead penalizes
each selected edge separately, allowing explicit
control over individual relationships. Its
robot--environment terms can be aggregated exactly
into one weighted residual per robot keypoint
plus a configuration independent constant.
Omitting this constant preserves the minimizers
and derivatives while reducing quadratic objective
assembly cost. Derivations are provided in the Appendix.

\subsection{Receding Horizon Joint Optimization}
\label{subsec:ECoRetarget}

Frame-wise retargeting optimizes each configuration with
earlier ones fixed, limiting the ability to
adjust preparatory motions in response to later frames. 
In principle, all robot configurations can be optimized jointly over the entire sequence. However, the resulting large-scale
nonconvex constrained optimization problem is computationally demanding and sensitive to initialization, potentially converging to
poor local solutions. ECoRetarget instead jointly optimizes
consecutive configurations within overlapping finite windows.

Let $\mathcal W_k=\{a_k,\ldots,b_k\}$ and
$Q_{\mathcal W_k}=(q_{a_k},\ldots,q_{b_k})$. Write
$\theta_t$ for the joint angle component of $q_t$.
The window problem is
\begin{equation}
\begin{aligned}
 \min_{Q_{\mathcal W_k}}\quad &
 \sum\nolimits_{t=a_k}^{b_k} E_t^{\mathrm{edge}}(q_t)
 +\lambda\sum\nolimits_{t=a_k}^{b_k}
\|q_t\ominus q_{t-1}\|_2^2,\\
 \mathrm{s.t.}\quad & \phi_j(q_t)\geq0,\\
 & \theta_{\min}\leq\theta_t\leq\theta_{\max},\\
 & v_{\min}\Delta t\leq\theta_t-\theta_{t-1}
 \leq v_{\max}\Delta t,\\
 & p_t^F(q_t)=p_{t-1}^F(q_{t-1}),
 \quad F\in\mathcal S_t.
\end{aligned}
\label{eq:window_optimization}
\end{equation}
Here $\ominus$ denotes the local configuration difference, including floating-base pose and joint angle displacements; 
$\phi_j$ is the signed distance of collision pair $j$;
$\theta_{\min},\theta_{\max}$ and $v_{\min},v_{\max}$
are joint position and velocity bounds, respectively; 
$\mathcal S_t$ contains the stance feet, and
$p_t^F$ denotes their horizontal contact point
positions. The equality imposes kinematic
no-slip, not dynamic feasibility. To allow
foot pivoting, the contact center may be
constrained instead. 
For $a_k>0$, $q_{{a_k}-1}$ is outside the window and fixed; the temporal regularizer penalizes frame-to-frame configuration changes. If $q_{b_k+1}$ is available, we hold it fixed and extend
the temporal regularizer, joint velocity bounds, and
stance-foot no-slip constraints to $t=b_k+1$.

Each window contains $W$ frames and advances by $S<W$, 
jointly reoptimizing $W-S$ previously 
visited frames with $S$ new frames. This allows
later reference poses to revise earlier
configurations, including preparatory motions
before contact transitions.
We use a few sequential quadratic programming (SQP) iterations
per window, linearizing the residuals and constraints
and solving quadratic subproblems under trust-regions.
Frame local interaction residuals and adjacent frame
constraints produce a sparse, banded temporal structure.
Multiple forward sweeps further refine the trajectory by revisiting previously optimized windows.

\subsection{Feasible Initialization for Window Optimization}
\label{subsec:elastic}

Newly introduced frames are initialized by copying the
preceding configuration. During rapid motion transitions,
particularly when several frames enter a window at once,
this may violate collision and/or contact constraints and
prevent local constrained optimization from proceeding.
We therefore employ an elastic feasibility restoration procedure~\cite{wachter2006implementation} to seek feasible starting configurations when possible, allowing constrained window optimization to proceed from valid initial states. The restoration phase minimizes constraint
violations rather than interaction objectives.

Let $\delta q$ stack the local configuration increments.
Linearizing collision and stance-foot
constraints and including joint velocity
bounds yields $A\delta q\leq b$;
stance-foot equalities are represented
as paired inequalities with prescribed tolerance.
Introducing nonnegative slack variables $s_i$
gives the restoration problem
\begin{equation}
\begin{aligned}
 \min_{\delta q,\;s\geq0}\quad &
 \sum\nolimits_i \frac{s_i}{\sigma_i}
 +\eta\sum\nolimits_{t\in\mathcal W_k}
 \|B_t\delta q_t\|_2^2\\
 \mathrm{s.t.}\quad & A\delta q\leq b+s,\\
 &\theta_{\min}\leq\theta_{\mathrm{o}}+P_{\mathrm{o}}\delta q
 \leq\theta_{\max},\\
 &\|B_t\delta q_t\|_2\leq\Delta_{\mathrm{res}},
 \quad t\in\mathcal W_k.
\end{aligned}
\label{eq:elastic_restoration}
\end{equation}
Here $B_t$ maps local increments to configuration
displacements, $P_{\mathrm{o}}$ extracts joint angle
increments, and $\theta_{\mathrm{o}}$ denotes the current
stacked joint angles. Each $s_i$ relaxes a linearized
constraint and $\sigma_i$ normalizes its violation;
$\eta>0$ penalizes unnecessary configuration changes and
$\Delta_{\mathrm{res}}$ limits the restoration step.
Successive linearizations progressively reduce violations.
The restored configuration is accepted only after the
original nonlinear constraints are satisfied within
prescribed tolerances; the subsequent retargeting
optimization uses no elastic slacks.

\subsection{Adaptive Horizon Expansion}
\label{subsec:adaptive}

A short default window saves computational time, but rapid
transitions may require more temporal coordination.
We identify restrictive window boundaries using multiplier
information from local SQP subproblems. For a window
$[a,b]$ with fixed left boundary
$q_L=q_{a-1}^{\mathrm{fixed}}$, consider the joint angle
velocity constraints
\begin{equation}
\begin{aligned}
 g_L^+&=\theta_a-\theta_L-\Delta\theta_{\max}\leq0,\\
 g_L^-&=\Delta\theta_{\min}-\theta_a+\theta_L\leq0.
\end{aligned}
\label{eq:left_kkt_constraints}
\end{equation}
Let $\mu_L^+,\mu_L^-\geq0$ be their multipliers.
By parametric optimization sensitivity analysis
~\cite{bonnans2000perturbation}, their contribution
to the derivative of the optimal window objective with
respect to the fixed boundary is
\begin{equation}
 \frac{\partial}{\partial\theta_L}
 (\mu_L^+g_L^++\mu_L^-g_L^-)
 =\mu_L^--\mu_L^+.
 \label{eq:left_sensitivity}
\end{equation}
This expression is not the full sensitivity: temporal
regularization and boundary contact constraints also
depend on the fixed configuration. In particular,
stance-foot no-slip multipliers contribute through foot
position Jacobians. Large boundary multipliers therefore
suggest that freeing earlier configurations may improve
the solution; multipliers from local quadratic subproblems
serve as approximate indicators, not guarantees.

In our tested motions, the original joint velocity limits
are seldom active. We therefore also monitor stance-foot
no-slip and trust-region multipliers, together with a
velocity screening test using thresholds tighter than the
original joint limits. The screening test triggers possible
expansion but does not alter the constraints imposed by
\eqref{eq:window_optimization}. 
When triggered, the window
is extended leftward by a fixed number of frames, up to
$W_{\max}$, and re-optimized; additional expansions can
be attempted if necessary. 
Only feasible candidates improving
the objective over the same expanded window
are retained. The next window resumes the
default length $W$.
This allows shorter windows to be used during relatively
smooth motions, while longer windows provide additional
temporal coordination during rapid transitions. 

Algorithm~\ref{alg:ECoRetarget} summarizes the procedure.
\begin{algorithm}[t]
\caption{Edge-based Coordinated Retargeting (ECoRetarget)}
\label{alg:ECoRetarget}
\footnotesize
\begin{algorithmic}[1]
\Require Human demonstration, robot and environment models;\\
$W$, $S$, $M$, $W_{\max}$
\Ensure Retargeted robot trajectory $Q$
\State Precompute per-frame interaction graphs \& RR/RO edge data
\State Initialize robot configurations in the first window $\mathcal W_0$
\For{$m=1,\ldots,M$}
    \For{each window $\mathcal W_k$ (length $W$, shift $S$)}
        \If{$m=1$}
            \State Initialize newly introduced frames
            \State Restore feasibility if necessary
        \EndIf
        \State Set temporal and boundary constraints
        \For{each SQP iteration of~\eqref{eq:window_optimization}}
            \State Restore feasibility if needed, then take an SQP step
            \State Repair any infeasible update and revert if repair fails
            \State Check boundary multipliers and velocity changes
            \If{Window expansion is triggered}
                \State Expand leftward, up to $W_{\max}$
                \State Re-optimize; accept feasible improvements
            \EndIf
        \EndFor
        \State Commit the feasible window update
    \EndFor
\EndFor
\State Validate the complete trajectory
\State \Return $Q$
\end{algorithmic}
\end{algorithm}

\section{Experimental Evaluation}
\label{sec:simulation}

We evaluate ECoRetarget using a Unitree G1 humanoid
model in MuJoCo, with human motion demonstrations
from LaFAN1 and OMOMO. Interaction graphs are
constructed from body keypoints and sampled object
or environment points. Through controlled comparisons,
we assess temporal coordination, edge-based interaction
matching, adaptive horizon expansion, and feasible
initialization.

We report interaction matching loss, constraint
feasibility, and computation time. Feasibility
is evaluated using collision, joint position,
joint velocity, and stance-foot constraints.
We also demonstrate the use of retargeted motions as references for
reinforcement learning policies executed on a
physical Unitree G1.

\subsection{Benefits of Temporally Coordinated Optimization}
\label{subsec:sim_temporal}

We first examine the benefits of temporal coordination
by comparing OmniRetarget's frame-wise optimization
with fixed Receding horizon optimization under the
same Laplacian interaction objective.
Adaptive horizon results are also included for comparison.
All Receding horizon variants use a default window
length of $W=8$ and shift $S=5$, with five local
optimization iterations per window visit.
We compare one and two forward sweeps.

\begin{figure}[t]
    \centering
    \begin{tikzpicture}[x={\dimexpr0.9094\columnwidth/142\relax},y=1mm]
        \node[anchor=south west,inner sep=0pt,outer sep=0pt,
              xshift=-0.076\columnwidth] at (48,0)
            {\includegraphics[width=\columnwidth]
            {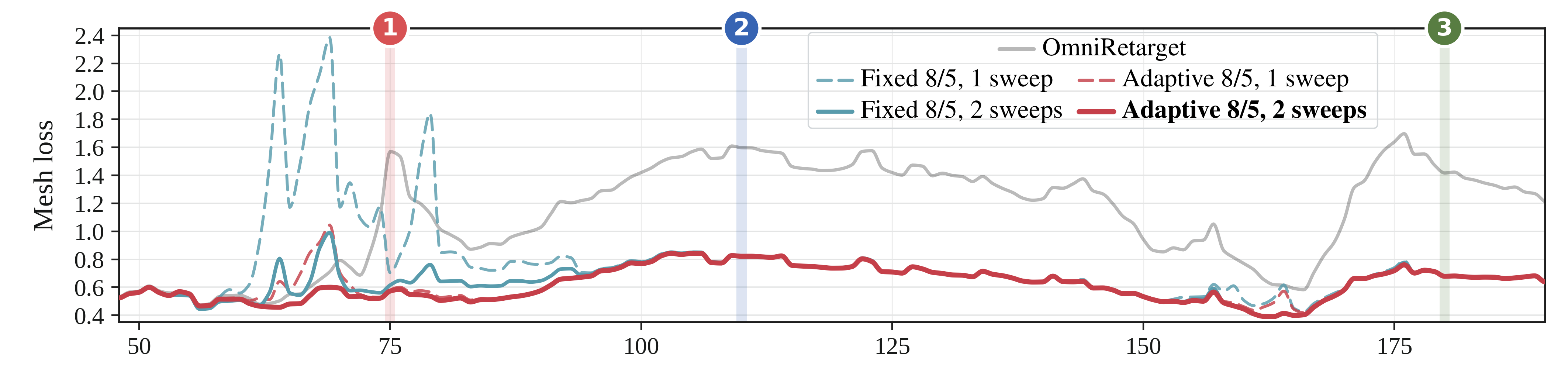}};

        \def\xa{48}
        \def\xb{81}
        \def\xc{135}
        \def\xd{190}
        \foreach \firstFrame/\lastFrame/\shadeColor/\phaseName in {
            \xa/\xb/red!12/Step onto block,
            \xb/\xc/blue!13/On block,
            \xc/\xd/green!12/Step down and exit}{
            \fill[\shadeColor] (\firstFrame,0) rectangle (\lastFrame,-2.5);
            \node[font=\tiny,inner sep=0pt] at
                ({(\firstFrame+\lastFrame)/2},-1.25) {\strut\phaseName};
            \draw[{Stealth[scale=0.7]}-{Stealth[scale=0.7]},line width=0.3pt]
                (\firstFrame,-2.6) -- (\lastFrame,-2.6);
        }

        \node[font=\scriptsize,inner sep=0pt] at
            ({(\xa+\xd)/2},-5.45) {Frame $t$};
    \end{tikzpicture}\par

    \newcommand{\snapshotrow}[2]{%
        {\footnotesize\bfseries #1\par}%
        \vspace{1.3mm}%
        \begin{overpic}[width=\columnwidth]{#2}
            \put(1.2,30){\color{black}\scriptsize $t=75$}
            \put(34.7,30){\color{black}\scriptsize $t=110$}
            \put(68.2,30){\color{black}\scriptsize $t=180$}
        \end{overpic}\par
    }

    \vspace{1.6mm}
    \snapshotrow{OmniRetarget}{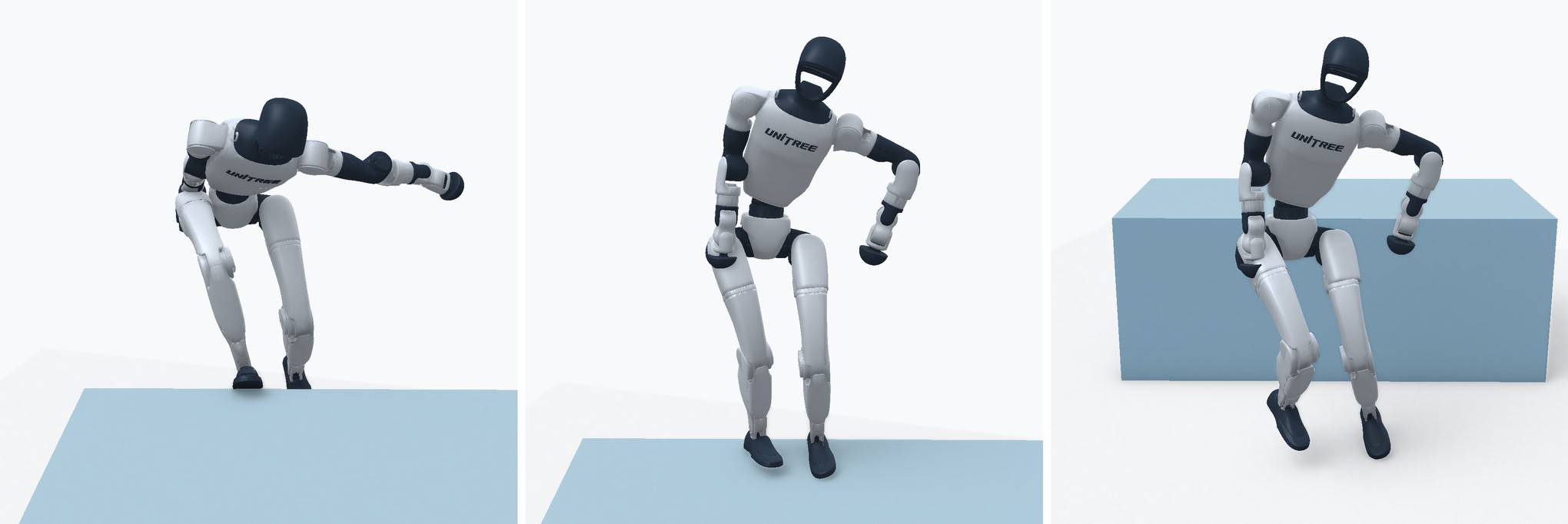}
    \vspace{1.6mm}
    \snapshotrow{Fixed 8/5 (2 sweeps)}{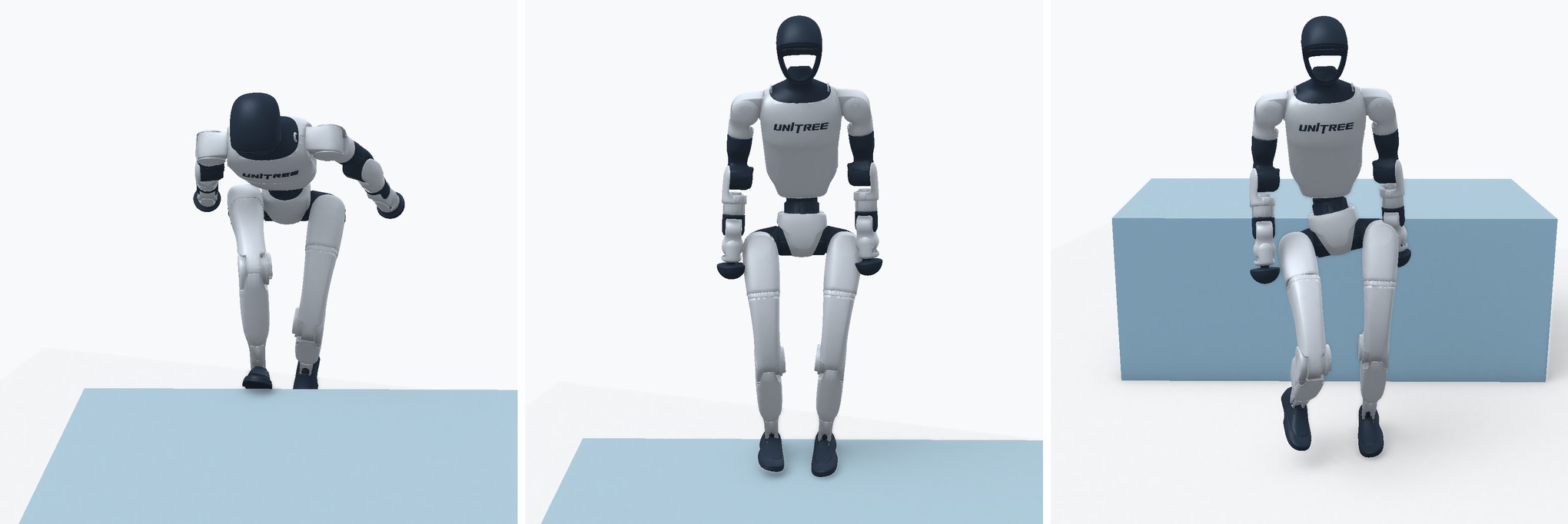}
    \vspace{1mm}

    \caption{
    Temporal coordination on a terrain traversal
    sequence from the OmniRetarget motion capture dataset.
    All methods use the Laplacian interaction objective.
    The top plot shows per-frame mesh losses for OmniRetarget
    and fixed and adaptive Receding horizon optimization
    (default $W=8$, $S=5$) after one and two forward sweeps.
    The snapshot rows compare OmniRetarget with fixed-window
    optimization after two sweeps at $t=75$, $110$, and $180$.
    }
    \label{fig:temporal_coordination}
\end{figure}

Fig.~\ref{fig:temporal_coordination} illustrates
a terrain traversal sequence involving jumping onto
an elevated block, moving across it, and stepping down.
At frame $75$, OmniRetarget exhibits a pronounced
mesh loss peak and a poorly coordinated whole-body
posture, whereas fixed-window optimization after
two forward sweeps achieves substantially lower
matching error and a more coherent posture.
Similar improvements are observed at frames $110$
and $180$, during traversal and stepdown.

Additional forward sweeps propagate corrections across overlapping windows, further reducing errors near terrain transitions.
The dataset-wide results in
Table~\ref{tab:ablation_results} provide further
evidence of the benefits of temporal coordination
on LaFAN1 and OMOMO.
The effects of adaptive horizon expansion are
examined separately in Sec.~\ref{subsec:sim_adaptive}.

\subsection{Edge-Based Interaction Matching}
\label{subsec:sim_edge}
We evaluate five retargeting variants on the common
subset of sequences successfully processed by
OmniRetarget: 75 of 77 LaFAN1 and
3,575 of 4,421 OMOMO sequences.
We compare OmniRetarget's frame-wise optimization
with four receding horizon (RH) variants combining
Laplacian or edge-based interaction objectives
with fixed or adaptive window lengths.
ECoRetarget denotes the adaptive edge-based variant.

All methods are evaluated using the same
inverse distance weighted edge loss defined in
Sec.~\ref{subsec:interaction}, regardless of the
objective used during optimization.
We first average the per-frame losses within each
sequence and then average across sequences.
The RG and RO metrics retain only robot--ground
and robot--object edges, respectively. 
All RH variants use $W=8$, $S=5$, and three
forward sweeps, with 20 iterations for first window fitting.
Adaptive variants permit expansion up to
$W_{\max}=20$, as described in
Sec.~\ref{subsec:adaptive}.
All five methods use identical Unitree G1 wrist
limits on OMOMO.

\begin{table}[t]
    \centering
    \caption{
    Ablation of temporal coordination, interaction
    objectives, and adaptive horizon expansion
    on LaFAN1 and OMOMO.
    }
    \label{tab:ablation_results}
    \footnotesize
    \setlength{\tabcolsep}{6pt}
    \renewcommand{\arraystretch}{1.12}
    \begin{tabular}{@{}lcccc@{}}
        \toprule
        & \multicolumn{2}{c}{LaFAN1}
        & \multicolumn{2}{c}{OMOMO} \\
        \cmidrule(lr){2-3}
        \cmidrule(lr){4-5}
        Method & Mesh & RG & Mesh & RO \\
        \midrule
        OmniRetarget (frame-wise)
            & 0.5130 & 0.1272 & 2.3350 & 1.7128 \\
        RH Laplacian (fixed)
            & 0.4173 & 0.1110 & 2.3138 & 1.7035 \\
        RH Laplacian (adaptive)
            & 0.3910 & 0.1019 & 2.2916 & 1.6945 \\
        RH edge-based (fixed)
            & 0.3634 & 0.1041 & 2.0159 & 1.5102 \\
        \textbf{ECoRetarget}
            & \textbf{0.3469} & \textbf{0.0964}
            & \textbf{2.0017} & \textbf{1.5030} \\
        \bottomrule
    \end{tabular}
\end{table}

As shown in Table~\ref{tab:ablation_results},
receding horizon optimization with the Laplacian
objective reduces mesh loss relative to frame-wise
OmniRetarget, particularly on LaFAN1.
Under matched fixed and adaptive horizon strategies,
the edge-based objective consistently achieves lower
mesh, RG, and RO losses than the Laplacian objective
on both datasets.
Adaptive horizon expansion provides further
improvements.
Overall, ECoRetarget achieves the lowest losses
across all four metrics, reducing mesh loss relative
to OmniRetarget by 32.4\% on LaFAN1 and
14.3\% on OMOMO.

Separately, we compare the Laplacian and edge-based interaction
objectives on all 4,421 OMOMO sequences using fixed
Receding horizon optimization with $W=8$, $S=5$,
and three forward sweeps.
The edge-based objective reduces the dataset-averaged
inverse distance weighted mesh loss from 2.4313 to
2.1559 (11.33\%), mean wrist position error from
90.73 to 82.87\,mm (8.7\%), and mean
wrist orientation error from $37.13^\circ$ to
$30.54^\circ$ (17.7\%).
The improvements in wrist position and orientation
indicate better preservation of task-relevant hand
poses beyond the interaction loss metric itself.

\begin{figure}[t]
    \centering
    \subfloat[Chair lifting\label{fig:edge_chair_lifting}]{
        \includegraphics[height=0.73\columnwidth]
            {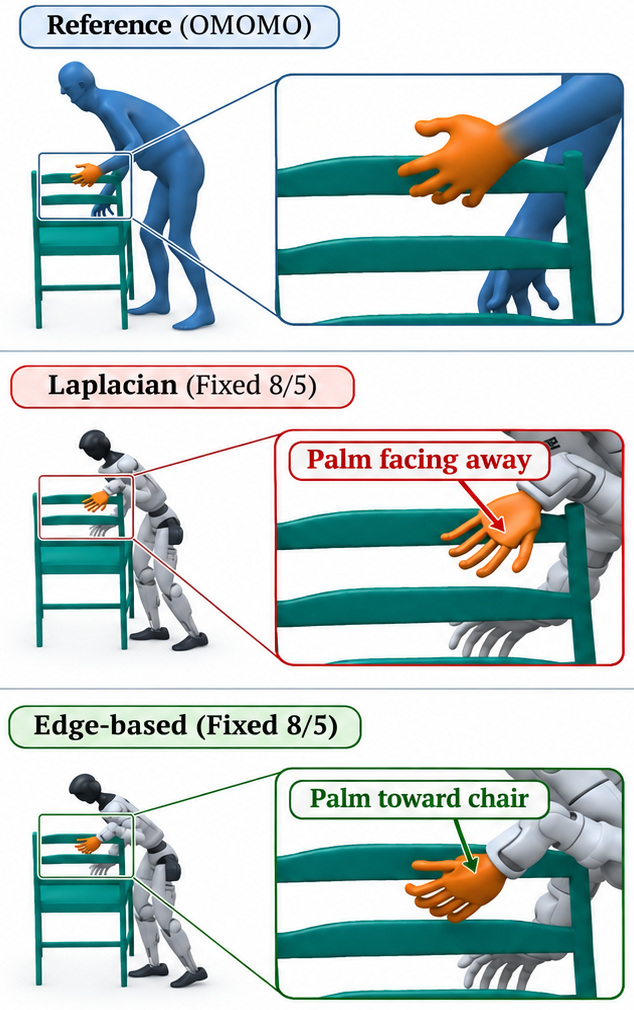}
    }
    \hfill
    \subfloat[Coat-rack grasping\label{fig:edge_coat_rack}]{
        \includegraphics[height=0.73\columnwidth]
            {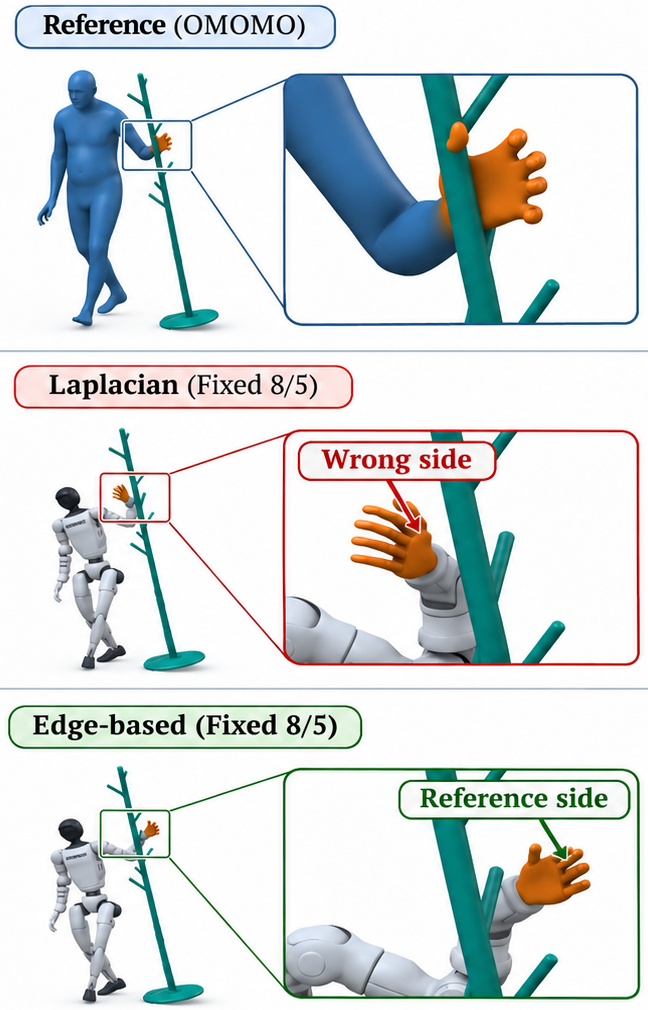}
    }
    \caption{
    Comparison of Laplacian and edge-based interaction
    matching on two OMOMO sequences.
    Each panel shows the human reference, Laplacian
    retargeting, and edge-based retargeting, with
    close-up views of the left hand interaction.
    Both methods use identical constraints, feasible
    initialization, and optimization procedures,
    with fixed windows ($W=8$, $S=5$) and
    three forward sweeps.
    }
    \label{fig:edge_interactions}
\end{figure}

Fig.~\ref{fig:edge_interactions} illustrates
differences in local hand--object relationships
on two representative OMOMO sequences.
During chair lifting, Laplacian matching produces
a hand posture with the back of the hand facing
the chair, whereas edge-based matching preserves
the reference palm orientation.
In the coat-rack example, Laplacian matching places
the hand on the opposite side of the rack,
while edge-based matching preserves the reference
hand--object relationship.
These examples illustrate interaction errors
not fully captured by aggregate matching losses.

We also evaluate the computational cost of
constructing the quadratic objective coefficients
$H$, $g$, and $c$.
We compare full and pruned Laplacian formulations
with direct and aggregated edge-based formulations.
Pruning removes configuration independent Laplacian
residuals at environment vertices without robot
neighbors, while edge aggregation replaces
robot--environment edge terms with equivalent
weighted residuals
(Appendix~C).

Table~\ref{tab:edge_complexity} reports the arithmetic
operations required for quadratic objective assembly
at different object sampling densities.
Although direct edge-based assembly is more expensive
than pruned Laplacian assembly, aggregation substantially
reduces the operation count.
At 1,000 object points, aggregation reduces objective assembly operations by approximately 3.1 times relative to the pruned Laplacian formulation.
Its assembly cost remains nearly constant across
the tested sampling densities, although the
overall runtime savings are modest because collision
detection and numerical optimization dominate.

\begin{table}[t]
    \centering
    \caption{
    Arithmetic operations (millions) required to
    construct the quadratic objective coefficients
    $H$, $g$, and $c$ at different object sampling
    densities.
    }
    \label{tab:edge_complexity}
    \footnotesize
    \setlength{\tabcolsep}{5pt}
    \renewcommand{\arraystretch}{1.15}
    \begin{tabular}{lccc}
        \toprule
        Method & 100 & 500 & 1000 \\
        \midrule
        Full Laplacian   & 1.856 & 5.101 & 9.157 \\
        Pruned Laplacian & 1.117 & 1.998 & 3.014 \\
        Direct Edge      & 3.167 & 4.497 & 5.813 \\
        Aggregated Edge  & \textbf{0.991}
                         & \textbf{0.978}
                         & \textbf{0.976} \\
        \bottomrule
    \end{tabular}
\end{table}

\subsection{Feasible Initialization}
\label{subsec:sim_initialization}

\begin{table}[t]
    \centering
    \caption{
    Constraint feasibility with and without feasible
    initialization on LaFAN1 (77 clips) and
    OMOMO (4,421 clips).
    }
    \label{tab:feasible_initialization}
    \footnotesize
    \setlength{\tabcolsep}{1pt}
    \renewcommand{\arraystretch}{1.05}
    \begin{tabular*}{\columnwidth}
        {@{\extracolsep{\fill}}llcccc@{}}
        \toprule
        & & \multicolumn{2}{c}{Frame-wise}
          & \multicolumn{2}{c}{Adaptive 8/5} \\
        \cmidrule(lr){3-4}
        \cmidrule(lr){5-6}
        Dataset & Init.
        & Clip (\%) & Frame (\%)
        & Clip (\%) & Frame (\%) \\
        \midrule
        LaFAN1 & Off & 0.00  & 19.54
                     & 0.00   & 75.50 \\
               & On  & 92.21 & 94.13
                     & \textbf{100.00} & \textbf{100.00} \\
        \midrule
        OMOMO  & Off & 0.02  & 18.44
                     & 0.00  & 12.93 \\
               & On  & 89.19 & 95.38
                     & \textbf{92.24} & \textbf{99.30} \\
        \bottomrule
    \end{tabular*}
\end{table}

We evaluate the proposed feasible initialization
procedure on all 77 LaFAN1 and 4,421 OMOMO sequences,
using frame-wise and adaptive 8/5 optimization.
Clip-level feasibility measures the percentage of
sequences satisfying all evaluated geometric
constraints at every frame, while frame-level
feasibility measures the percentage of feasible
frames across the dataset.
The constraints include collision avoidance,
stance-foot horizontal constraints, joint limits, and joint velocity constraints.

As shown in Table~\ref{tab:feasible_initialization},
without feasible initialization, at most 0.02\%
of sequences are fully feasible.
Enabling the procedure increases clip-level
feasibility to 89.19--100\% and frame-level
feasibility to 94.13--100\%.
With feasible initialization enabled, adaptive 8/5
optimization further improves both metrics,
achieving 100\% feasibility on LaFAN1 and
92.24\% clip-level and 99.30\% frame-level
feasibility on OMOMO.

\subsection{Adaptive Horizon Expansion}
\label{subsec:sim_adaptive}

\begin{table}[t]
    \centering
\caption{
LaFAN1 sequence-averaged mesh loss and cumulative
wall time (s) after successive forward sweeps.
}
    \label{tab:adaptive_results}
    \footnotesize
    \setlength{\tabcolsep}{2pt}
    \renewcommand{\arraystretch}{1.22}
    \begin{tabular*}{\columnwidth}{
        @{\extracolsep{\fill}}
        l
        rr
        @{\hspace{6pt}}
        rr
        @{\hspace{6pt}}
        rr
        @{}
    }
        \toprule
        & \multicolumn{2}{c}{1 sweep}
        & \multicolumn{2}{c}{2 sweeps}
        & \multicolumn{2}{c}{3 sweeps} \\
        \cmidrule(lr){2-3}
        \cmidrule(lr){4-5}
        \cmidrule(lr){6-7}
        Method
        & Mesh & Time 
        & Mesh & Time
        & Mesh & Time \\
        \midrule
        OmniRetarget
        & 0.5168 & 1445
        & 0.5140 & 2833
        & 0.5130 & 4238 \\
        RH Lap. (fixed)
        & 0.5150 & 217
        & 0.4360 & 405
        & 0.4173 & 583 \\
        RH Lap. (adaptive)
        & 0.4418 & 306
        & 0.3987 & 519
        & 0.3910 & 710 \\
        RH edge (fixed)
        & 0.4336 & 210
        & 0.3757 & 385
        & 0.3634 & 546 \\
        \textbf{ECoRetarget}
        & \textbf{0.3818} & 280
        & \textbf{0.3516} & 478
        & \textbf{0.3469} & 649 \\
        \bottomrule
    \end{tabular*}
\end{table}

We evaluate the effects of adaptive horizon expansion
on geometric matching and computational cost.
As illustrated in Fig.~\ref{fig:temporal_coordination},
adaptive expansion suppresses the pronounced
first sweep error peaks near terrain transitions.
The difference decreases after additional sweeps,
as fixed-window optimization progressively refines
previously optimized configurations.

To illustrate the expansion mechanism, consider
a window starting at frame $t=60$.
An active stance-foot boundary constraint triggers
successive leftward expansions from $8$ to $13$,
$18$, and $20$ frames, while the multiplier based
indicator decreases from $0.1829$ to $0.00343$.
Across three forward sweeps, stance-foot boundary
multipliers trigger $57$ of $59$ retained expansions;
the remaining expansions are triggered by
trust-region multipliers or velocity-based screening.
These observations illustrate how expansion relaxes
restrictive window boundaries by allowing earlier
configurations to be jointly adjusted.

Table~\ref{tab:adaptive_results} reports
sequence-averaged mesh loss and cumulative wall
time across the 75 LaFAN1 sequences.
Adaptive expansion reduces mesh loss under both
Laplacian and edge-based objectives, with larger
improvements during the first sweep.
After three sweeps, the adaptive edge-based method
reduces mesh loss from $0.3634$ to $0.3469$
relative to fixed $8/5$ optimization, with
an $18.9\%$ increase in wall time.
Notably, ECoRetarget after two sweeps achieves
lower mesh loss than fixed edge-based optimization
after three sweeps ($0.3516$ versus $0.3634$),
while requiring less cumulative wall time
($478$ versus $546$\,s per sequence).
Thus, adaptive expansion can attain better
matching quality with fewer optimization sweeps.

\subsection{Real Robot Experiments}
\label{subsec:experiments}

We evaluate the use of ECoRetarget generated motions
as references for reinforcement learning on a physical
Unitree G1 humanoid through two tasks: elevated-box
jumping and basketball pickup and placement.
The jumping policy is trained using the RL
implementation from OmniRetarget~\cite{omniretarget},
while the basketball manipulation policy uses
SuperMimic~\cite{liaoSuperMimic2026}.

\begin{figure}[t]
  \centering
  \robotfigrow
    {(a) Preparation}{(b) Takeoff}{(c) Box landing}
    {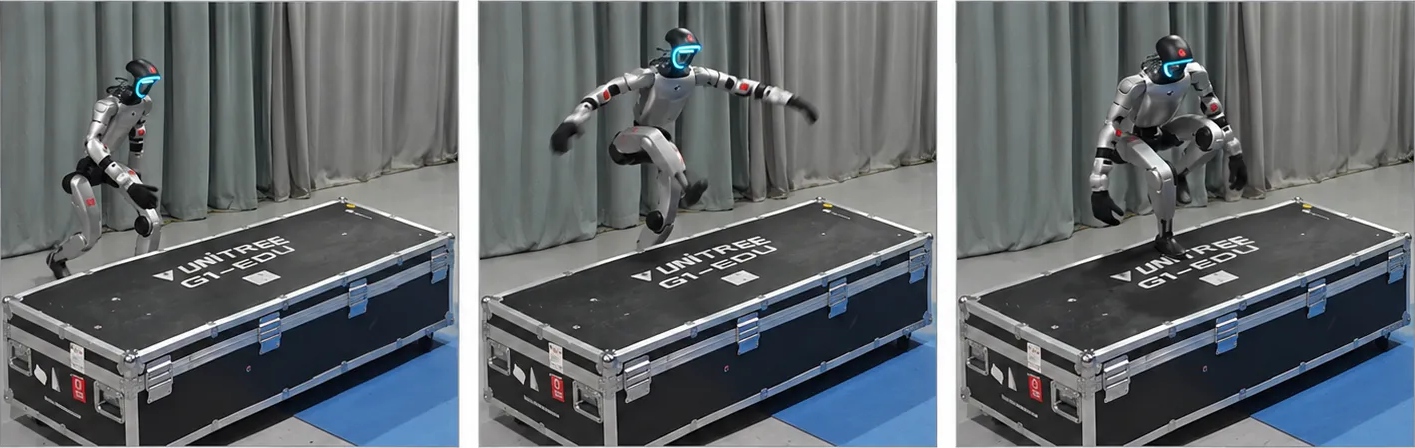}
    {1.60 s}{2.00 s}{2.40 s}
  \vspace{4pt}
  \robotfigrow
    {(d) On platform}{(e) Jump off}{(f) Ground landing}
    {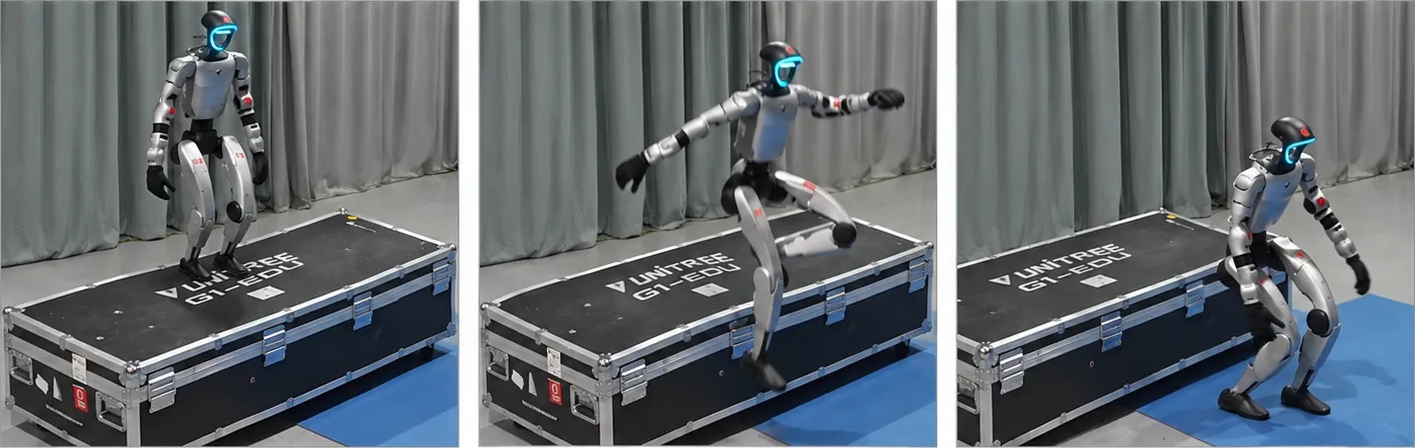}
    {3.50 s}{5.10 s}{5.40 s}
  \vspace{-2pt}
  \caption{
  Unitree G1 performing elevated-box jumping using
  a policy trained with the RL implementation from
  OmniRetarget and motion references from ECoRetarget.
  }
  \label{fig:real_robot_jump}
\end{figure}

\begin{figure}[t]
  \centering
  \robotfigrow
    {(a) Bend down}{(b) Grasp ball}{(c) Lift ball}
    {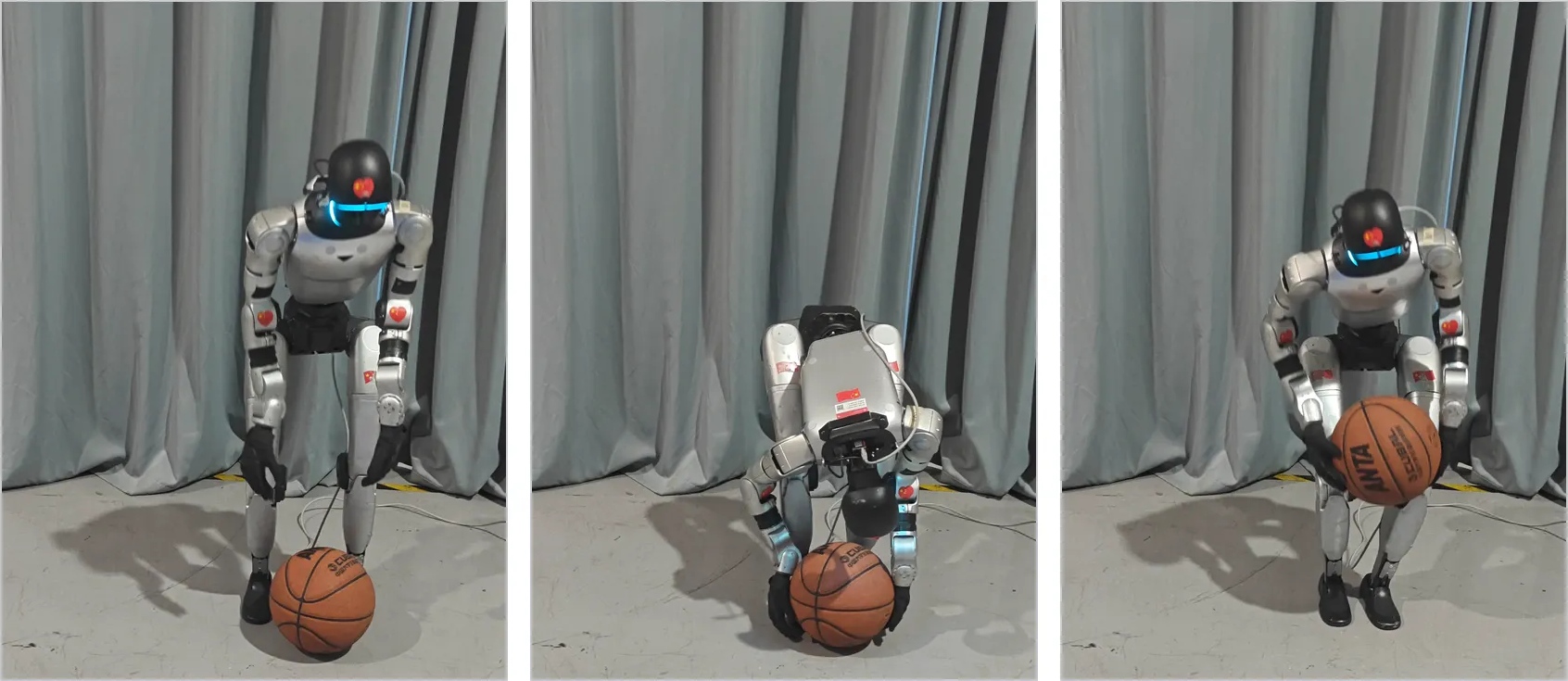}
    {3.75 s}{4.55 s}{5.17 s}
  \vspace{4pt}
  \robotfigrow
    {(d) Hold ball}{(e) Lower ball}{(f) Place on ground}
    {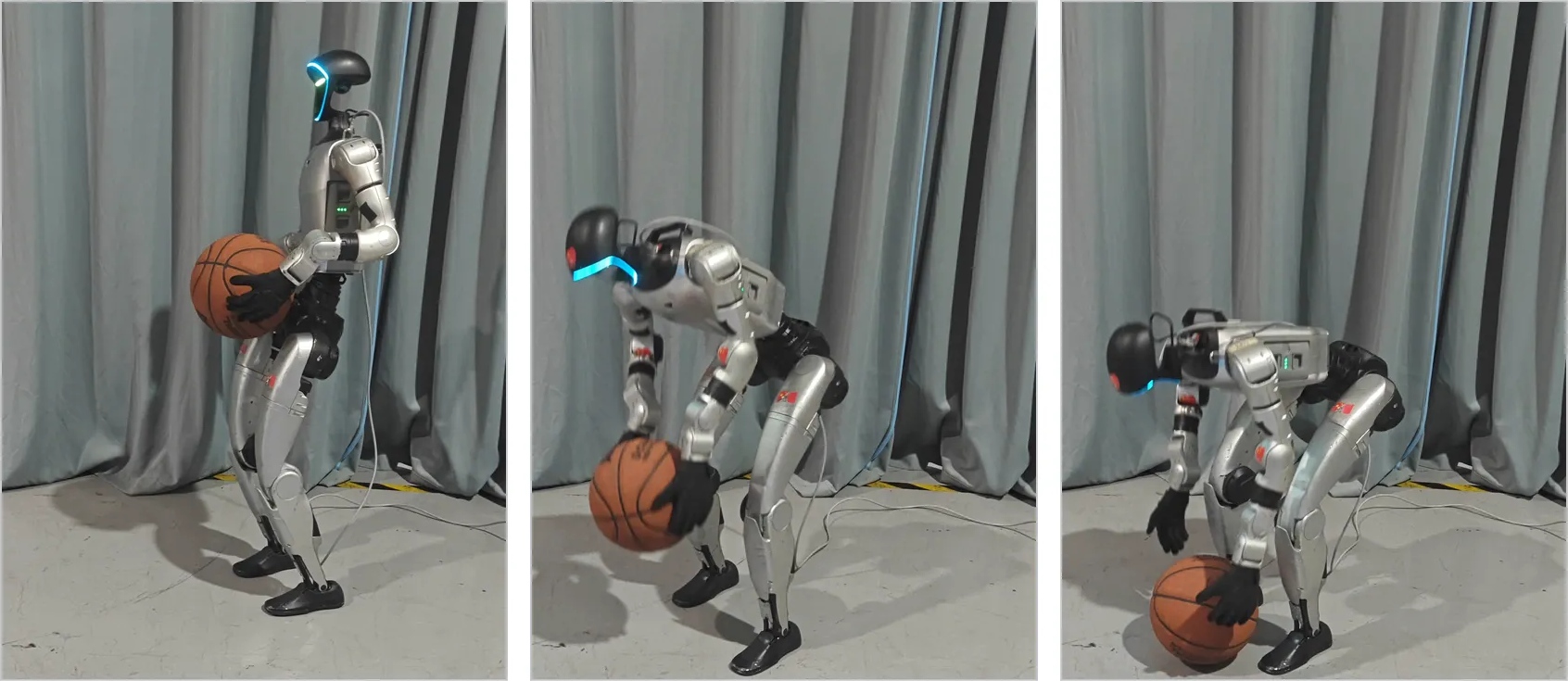}
    {6.40 s}{8.45 s}{9.12 s}
  \vspace{-2pt}
  \caption{
  Unitree G1 performing basketball pickup and placement
  using a policy trained with SuperMimic and motion
  references from ECoRetarget.
  }
  \label{fig:real_robot_basketball}
\end{figure}

Fig.~\ref{fig:real_robot_jump} shows the elevated-box
jumping task, based on the motion sequence examined
in Fig.~\ref{fig:temporal_coordination}.
The robot jumps onto the box, stabilizes, and
subsequently jumps down, executing multiple contact
transitions.
Fig.~\ref{fig:real_robot_basketball} shows the robot
bending down to grasp a basketball, lifting it with
both hands, returning upright, and placing it on
the ground.
These experiments demonstrate that ECoRetarget
provides motion references suitable for downstream
RL training and physical execution in both
dynamic whole-body motion and object manipulation.

\section{Conclusion}
\label{sec:conclusion}

We presented ECoRetarget, an interaction preserving
humanoid motion retargeting method combining
edge-based interaction matching with constrained
Receding horizon joint optimization.
The edge-based objective directly penalizes interaction errors without Laplacian averaging or its additional shared-neighbor coupling, while overlapping temporal windows
allow previously optimized configurations to be
revisited and refined.
Elastic feasibility restoration and adaptive
horizon expansion further improve initialization
reliability and temporal coordination.

Experiments on LaFAN1 and OMOMO demonstrate
improved interaction matching and geometric
feasibility, with adaptive expansion providing
a favorable tradeoff between matching quality
and computational cost.
Real robot experiments on the Unitree G1 further
demonstrate the utility of the retargeted motions
as references for reinforcement learning policies
in dynamic locomotion and object manipulation.
Future work will investigate incorporating
dynamic feasibility and contact force constraints
directly into the retargeting optimization.

\section*{Appendix. Mathematical Analysis of Interaction Objectives}
\label{app:laplacian_analysis}

\subsection{Laplacian Residuals and Objectives Analysis}

At each frame, an interaction graph
$\mathcal G_t=(\mathcal V_t,\mathcal E_t)$ is constructed
using Delaunay tetrahedralization, as in
OmniRetarget~\cite{omniretarget}.
Its vertices comprise robot keypoints
$\mathcal R_t$ and environment points $\mathcal O_t$,
with $\mathcal V_t=\mathcal R_t\cup\mathcal O_t$.
For vertex positions $P=\{p_i\}_{i\in\mathcal V_t}$,
the Laplacian coordinate of vertex $i$ is
\begin{equation}
\mathcal L_{t,i}(P)=p_i-
\sum_{j\in\mathcal N_t(i)}w_{ij}p_j,
\label{eq:laplacian_coordinate}
\end{equation}
where $\mathcal N_t(i)$ denotes the neighbors of $i$,
and $w_{ij}$ are nonnegative weights satisfying
$\sum\nolimits_{j\in\mathcal N_t(i)}w_{ij}=1$.

Let $P_t^H$ and $P_t^R(q_t)$ denote the reference
and target vertex positions, respectively.
The target positions include robot keypoints obtained
from forward kinematics and prescribed environment points.
The reference and target point sets share the same
graph connectivity and Laplacian weights. 
The Laplacian residual and objective are
\begin{align}
r_{t,i}(q_t)
&=\mathcal L_{t,i}(P_t^R(q_t))
-\mathcal L_{t,i}(P_t^H),
\label{eq:laplacian_residual}\\
E_t^{\mathrm{Lap}}(q_t)
&=\sum_{i\in\mathcal V_t}\|r_{t,i}(q_t)\|^2.
\label{eq:laplacian_energy}
\end{align}

Define the robot keypoint error as
$e_{t,i}(q_t)=p_{t,i}^R(q_t)-p_{t,i}^H$
for $i\in\mathcal R_t$, and the environment error
as $a_{t,j}=p_{t,j}^R-p_{t,j}^H$
for $j\in\mathcal O_t$.
The latter is independent of $q_t$ but need not vanish,
as reference and target environment geometries may differ.
For convenience, we use $e_{t,i}$ to denote the position 
error of any vertex, with $e_{t,j}=a_{t,j}$ for environment vertices. We get
\begin{equation}
r_{t,i}(q_t)=
\sum_{j\in\mathcal N_t(i)}
w_{ij}(e_{t,i}-e_{t,j}).
\label{eq:laplacian_residual_expansion}
\end{equation}
Thus, the Laplacian residual averages the relative
displacement errors of incident edges.

We henceforth omit the time index and hold the graph,
weights, and prescribed environment positions fixed.
Let
$\mathcal O_1=\{j\in\mathcal O:
\mathcal N(j)\cap\mathcal R\neq\emptyset\}$
denote environment vertices adjacent to robot keypoints.

\begin{proposition}
\label{prop:constant_environment}
For any $j\in\mathcal O\setminus\mathcal O_1$,
the Laplacian residual is independent of $q$.
Removing such residuals does not change the minimizers
or configuration derivatives of the objective.
\end{proposition}
\begin{proof}
Since $j$ has no robot neighbors,
$r_j=a_j-\sum\nolimits_{l\in\mathcal N(j)}w_{jl}a_l$,
which is independent of $q$.
Its squared residual therefore contributes only a constant.
\end{proof}

Consequently,
\begin{equation}
E^{\mathrm{Lap}}(q)=E^{\mathrm{Active}}(q)+C_{\mathrm{far}},
\label{eq:active_equivalence}
\end{equation}
where
$E^{\mathrm{Active}}(q)=
\sum\nolimits_{i\in\mathcal R}\|r_i(q)\|^2+
\sum\nolimits_{j\in\mathcal O_1}\|r_j(q)\|^2$
and
$C_{\mathrm{far}}=
\sum\nolimits_{j\in\mathcal O\setminus\mathcal O_1}\|r_j\|^2$.
The original graph connectivity and weights remain unchanged.

\subsection{Edge Error Cancellation and Shared Neighbor Coupling}

For an incident edge $\{i,j\}$, the relative displacement
error defined in~\Eq{eq:edge_residual} is $g_{ij}(q)=e_i-e_j$.
Define the Laplacian and weighted incident edge energies
at vertex $i$ as
$E_i^{\mathrm{Lap}}=
\|\sum\nolimits_{j\in\mathcal N(i)}w_{ij}g_{ij}\|^2$
and
$E_i^{\mathrm{inc}}=
\sum\nolimits_{j\in\mathcal N(i)}w_{ij}\|g_{ij}\|^2$.

\begin{proposition}
\label{prop:variance_identity}
For nonnegative normalized weights,
\begin{equation}
E_i^{\mathrm{inc}}=E_i^{\mathrm{Lap}}+
\frac12\sum_{j,k\in\mathcal N(i)}
w_{ij}w_{ik}\|g_{ij}-g_{ik}\|^2.
\label{eq:variance_identity}
\end{equation}
\end{proposition}

\begin{proof}
The identity follows by expanding the pairwise
squared differences and using
$\sum\nolimits_jw_{ij}=1$.
\end{proof}

The Laplacian objective penalizes the weighted average of neighboring
edge errors rather than each edge error individually. 
As a result, errors on different edges may cancel,
producing a small residual despite poorly preserved
individual interactions.
However, if a robot vertex is connected only to fixed
environment vertices, then
$g_{ij}-g_{ik}=a_k-a_j$ is independent of $q$.
From \Eq{eq:variance_identity}, the two vertex-wise energies differ
only by a constant.

Implicit coupling can also arise when multiple robot
keypoints share a common environment neighbor.
For such an environment vertex $j$, write
\begin{equation}
r_j(q)=b_j-
\sum_{k\in\mathcal N(j)\cap\mathcal R}
w_{jk}e_k(q),
\label{eq:shared_neighbor_residuals}
\end{equation}
where
$b_j=a_j-\sum\nolimits_{l\in\mathcal N(j)\cap\mathcal O}
w_{jl}a_l$ is independent of $q$.
Squaring this residual introduces cross terms
$2\sum\nolimits_{k<l}w_{jk}w_{jl}e_k(q)^Te_l(q)$,
where $k,l$ are distinct robot neighbors of $j$.
These terms couple robot keypoint errors even without
 direct edges connecting these keypoints.
The proposed edge-based objective avoids this additional
coupling by penalizing robot--environment edges
individually, while retaining coupling through robot
kinematics and explicit robot--robot edges.

Note that $E_i^{\mathrm{inc}}$ differs from the proposed
objective in~\eqref{eq:edge_objective}, which evaluates
each selected undirected edge once with an independently
assigned weight.

\subsection{Exact Aggregation of Robot--Environment Edge Terms}
\label{app:edge_aggregation}

Robot--environment edge residuals sharing a robot
keypoint depend on the same configuration dependent
position and can therefore be aggregated exactly.

\begin{proposition}
\label{prop:edge_aggregation}
For a robot vertex $i$ and an adjacent environment
vertex $j$, the edge residual is
\begin{equation}
g_{ij}(q)=p_i^R(q)-a_{ij},
\quad
a_{ij}=p_j^R+p_i^H-p_j^H,
\label{eq:aggregation_target}
\end{equation}
where $a_{ij}$ is independent of $q$.
For nonnegative edge weights $\omega_{ij}$, define
\begin{equation}
w_i=\sum_j\omega_{ij},
\qquad
\bar a_i=\frac{\sum\nolimits_j\omega_{ij}a_{ij}}{w_i},
\label{eq:aggregation_weights}
\end{equation}
where $w_i>0$ and both sums include only the
environment neighbors of $i$.
Then
\begin{equation}
\sum_j\omega_{ij}\|g_{ij}(q)\|^2
=w_i\|p_i^R(q)-\bar a_i\|^2+C_i,
\label{eq:edge_aggregation}
\end{equation}
where
$C_i=\sum\nolimits_j\omega_{ij}\|a_{ij}\|^2
-w_i\|\bar a_i\|^2$
is independent of $q$.
\end{proposition}

\begin{proof}
Expanding the squared norms and completing the
weighted square gives~\eqref{eq:edge_aggregation}.
Since the reference and environment positions and
edge weights are fixed, $C_i$ is independent of $q$.
\end{proof}

Applying~\eqref{eq:edge_aggregation} to all robot--environment edges gives
\begin{equation}
\begin{aligned}
E_t^{\mathrm{edge}}(q_t)
={}&\sum_{\{i,j\}\in\mathcal E_t^{RR}}
\omega_{t,ij}\|g_{t,ij}(q_t)\|^2\\
&+\sum_{\substack{i\in\mathcal R_t\\w_{t,i}>0}}
w_{t,i}\|p_{t,i}^R(q_t)-\bar a_{t,i}\|^2+C_t,
\end{aligned}
\label{eq:aggregated_edge_objective}
\end{equation}
where $C_t$ is independent of $q_t$.

Omitting $C_t$ does not change the minimizers or
configuration derivatives.
Thus, robot--environment interactions require only
one weighted residual per robot keypoint, while
robot--robot edges retain their original form,
reducing the cost of constructing the local
quadratic objective.


\end{document}